\documentclass[11pt]{article}

\usepackage[a4paper,margin=1in]{geometry}
\usepackage{amsmath,amssymb,amsfonts}
\usepackage{graphicx}
\usepackage{booktabs}
\usepackage{array}
\usepackage[hypertexnames=false]{hyperref}
\usepackage{algorithm}
\usepackage[noend]{algpseudocode}
\usepackage{siunitx}

\newcommand{\EUR}[1]{\text{EUR }#1}
\newcommand{\Aset}{\mathcal{A}}
\newcommand{\Cset}{\mathcal{C}}
\newcommand{\Pset}{\mathcal{P}}
\newcommand{\Xset}{\mathcal{X}}
\newcolumntype{L}[1]{>{\raggedright\arraybackslash}p{#1}}

\title{A Modular Framework for Disruption-Aware Infrastructure Maintenance Planning:\
Endogenous Project Formation, Counterfactual Service Loss, and Evidence from Copenhagen}
\author{Duc Trung Hoang, Gonzalo de Le\'on, Dimitrios Papageorgiou, \\
Roberto Galeazzi, and Asmus Skar Christiansen\\
\small Technical University of Denmark (DTU)\\
\small \texttt{<dtrho,gdele,dimpa,roga,asska@dtu.dk>}
\thanks{This work is supported by the Horizon Europe project EvoRoads on Evolutionary Solutions for Realising a Holistic Safe System Approach for All Road Users. Grant agreement ID: 101147850.}}
\date{}

\begin{document}
\maketitle

\begin{abstract}
Maintenance planning for networked infrastructure is often separated into two decisions: identifying assets in poor condition and deciding which interventions fit the available budget. This separation overlooks a practical consequence of maintenance: taking an asset out of service can alter flows throughout the network and impose losses on its users. We formulate a modular data-to-decision framework that links asset-condition observations, endogenous formation of implementable projects, counterfactual service-flow analysis, and budgeted portfolio selection. The framework is general at the level of interfaces. Its condition, intervention, flow, and loss modules are deliberately domain-specific, while the project-generation and portfolio-selection logic is retained across applications. The empirical specialization uses pavement measurements and an OpenStreetMap road graph in the Copenhagen area. Candidate workzones are generated from condition-derived hotspots, and their service consequences are estimated from multi-origin--destination rerouting under simulated closures. Accounting for disruption changes the preferred portfolio under the same budget. Across 30 independent OD samples, the three most disruptive projects retain their ranks in every replicate, while the automatically scaled disruption-aware model selects the same low-disruption project in 29 runs. The results show not only that service disruption can affect maintenance priorities, but also the budget and preference regimes in which the decision changes. The Copenhagen application establishes the usefulness of the architecture for a road network; transfer to other infrastructures requires replacement and validation of the corresponding physical service model.
\end{abstract}

\section{Introduction}

Maintenance decisions in networked infrastructure are rarely local in their consequences. A road closure diverts trips, an isolated pipe changes hydraulic supply, and an unavailable power line redistributes electrical flows. In each case, the intervention may be justified by the condition of a particular asset, but the temporary loss is determined by the position of that asset in the operating network. A project with a strong maintenance case can therefore be difficult to execute, while a project of comparable condition benefit can impose a much smaller service burden. This distinction becomes more important as maintenance models move from single assets to systems with economic, structural, and resource dependencies \cite{dejonge2020maintenance}.

Classical maintenance optimization provides a well-established basis for balancing intervention benefits, costs, and reliability considerations \cite{dekker1996maintenance,dejonge2020maintenance}. Infrastructure-management studies have extended this logic to the scheduling of inspection and renewal for large assets, probabilistic bridge maintenance, and system-level pavement resurfacing \cite{kleiner2001scheduling,liu2004bridge,sathaye2011pavement}. These formulations give careful attention to deterioration, uncertainty, life-cycle performance, and resource allocation. The service loss created while an intervention is being carried out, however, is often represented only indirectly or left outside the project-selection model.

For networked infrastructure, assigning a fixed disruption penalty to each candidate before examining the operating system can obscure the mechanism that produces the loss. Research on infrastructure interdependencies distinguishes physical and functional relationships from purely geographic or topological proximity \cite{rinaldi2001interdependencies,ouyang2014interdependent}. Related reviews show that vulnerability assessment requires a model of how the infrastructure supplies its service and how system performance changes after a disturbance \cite{yusta2011critical,zio2016critical}. The planning problem considered here lies at the intersection of these observations. Maintenance needs arise from asset data, whereas the consequences of executing the resulting projects arise from the service network.

This distinction is especially visible in transport systems. Vulnerability and resilience studies evaluate consequences through service-oriented quantities such as travel time, accessibility, and demand served, rather than through failed-link counts alone \cite{mattsson2015vulnerability,faturechi2015performance}. The same modelling principle can be carried to another infrastructure, but the state and flow equations cannot simply be copied. For example, statistical models of water-main deterioration concern the probability and timing of physical failure \cite{kleiner2001watermains}; the service effect of isolating a pipe must still be evaluated with a hydraulic model. The generalization proposed here therefore separates the transferable decision architecture from the domain-specific physics.

This paper develops a framework in which these quantities are produced within the planning workflow rather than supplied as an unrelated list of project attributes. Asset observations are first converted into maintenance-need scores. Candidate assets are then grouped into implementable projects. For each project, an intervention operator changes the capacity or availability of the affected assets, and a domain-appropriate flow model is solved in both the baseline and intervention states. The difference between the two states gives a project-level service loss. A portfolio model finally trades maintenance benefit against disruption under budget, safety, resource, and compatibility constraints.

The term \emph{general framework} requires some care. We do not assume that shortest-path routing can represent water, power, rail, or telecommunication systems. Generality resides in the interfaces between the condition, project-generation, intervention, service-flow, loss, and optimization modules. The physical content of those modules must be adapted and validated for the infrastructure under study. This distinction avoids treating a road-specific approximation as a universal infrastructure model.

The empirical study specializes the architecture to predictive pavement maintenance in the Copenhagen area. LiRA-based pavement observations are converted into segment-level maintenance scores and spatially coherent candidate workzones. Their traffic consequences are screened by comparing shortest-path travel times before and after closure on an OpenStreetMap (OSM) graph. Because the available data do not include calibrated OD demand or observed traffic assignment, the resulting quantity is reported as a network-disruption screening proxy rather than measured vehicle-hours.

The paper makes four contributions. First, it provides a modular formulation connecting asset-level observations to portfolio decisions. Second, it treats the candidate-project set as an output of the condition and project-generation stages rather than an entirely exogenous input. Third, it estimates temporary service loss through counterfactual network simulation. Fourth, it studies \emph{portfolio switching}: whether, and under which budgets and disruption preferences, the disruption-aware decision differs from a condition-and-cost plan. This last contribution turns a modelling extension into an empirical question that can be tested directly.

\section{Related Work and Research Gap}

\subsection{Condition information and maintenance projects}

Vehicle sensing and road-condition monitoring now make it possible to evaluate pavement condition at a spatial resolution well below the level at which maintenance is normally contracted. LiRA-CD, used in this study, contains vehicle measurements and reference road-condition surveys from highway and urban roads in the Copenhagen area \cite{skar2023lira,skar2023iot,asmus2023road}. Segment-level indicators such as roughness, texture, and rutting can support a statistical maintenance model, but a planning method must still convert scattered observations into work packages.

Density-based clustering is useful for that conversion because it can identify irregular spatial groups without fixing their number in advance \cite{ester1996dbscan}. Related pavement studies use clustering to delineate sections or rank maintenance needs \cite{zhao2022pavementpriority,liu2023asphaltclustering}. Our earlier work used spatial clustering to form condition-driven hotspots and estimate their benefits and costs \cite{hoang2025predictive}. The present study retains this project-formation stage and adds the service consequences of carrying out the projects. The distinction is important: an asset-level condition score, an implementable project, and the benefit obtained after intervention are not interchangeable objects.

\subsection{Network consequences of maintenance}

Maintenance and routing have been coupled in settings such as disrupted vehicle operations and technician scheduling \cite{LI2009711,LOPEZSANTANA2016199}. Pavement works pose a different network-level question because the maintenance activity itself changes the links available to many users. Road-network vulnerability studies commonly assess link or area disruptions by changes in travel time, accessibility, or diversion routes \cite{jenelius2006importance,jenelius2012gridvulnerability,redzuan2022diversion}. OSM provides an open and reproducible network representation for this purpose \cite{BOEING2017126,BRIEM2019104,zilske2011osm}.

Full traffic assignment would require demand, capacity, and calibration data that are not available in the present pilot. We therefore use a lighter counterfactual calculation based on free-flow shortest-path rerouting. It is intended to screen the relative disruption of candidate workzones and to test whether this information changes the selected portfolio. It is not presented as a replacement for a calibrated transport model.

\subsection{Research questions}

The study addresses three questions:
\begin{enumerate}
  \item Can condition-derived asset observations be connected to network-level service consequences within one coherent maintenance-planning architecture?
  \item Does counterfactual disruption information change the selected portfolio relative to condition-and-cost planning?
  \item Are the resulting project rankings and portfolio switches stable to the main assumptions of the road-network screening model?
\end{enumerate}

\section{General Disruption-Aware Maintenance Framework}

\subsection{System and asset representation}

Let $G=(V,E)$ denote a networked infrastructure system with asset set $\Aset$. Depending on the application, an asset may be a road segment, rail section, pipe, power line, or communication link. Asset $a\in\Aset$ has a condition vector $z_a\in\mathbb{R}^{p}$, a location $y_a\in\mathbb{R}^{d}$, and operational attributes such as nominal capacity, direction, or service class.

The planning units are projects $c\in\Cset$. Project $c$ contains an asset subset $\Aset_c\subseteq\Aset$ and has cost $k_c$, duration $\tau_c$, maintenance benefit $M_c$, disruption $D_c$, and binary decision $x_c$. The project set is produced after condition assessment; it need not be known before the data are examined.

\begin{figure}[t]
  \centering
  \setlength{\fboxsep}{7pt}
  \fbox{\begin{minipage}{0.94\linewidth}
  \centering
  \textbf{Condition data} $\xrightarrow{\ f_\theta\ }$
  \textbf{maintenance need} $\xrightarrow{\ \Gamma\ }$
  \textbf{candidate projects}\\[5pt]
  $\xrightarrow{\ I_c\ }$
  \textbf{intervention state} $\xrightarrow{\ \Phi\ }$
  \textbf{service response} $\xrightarrow{\ L\ }$
  \textbf{disruption}\\[5pt]
  $\xrightarrow{\ \text{budget, safety, and resource constraints}\ }$
  \textbf{selected portfolio}
  \end{minipage}}
  \caption{Modular data-to-decision architecture. The interfaces and decision sequence are retained across applications; the physical contents of $f_\theta$, $I_c$, $\Phi$, and $L$ are domain-specific.}
  \label{fig:general_architecture}
\end{figure}

Table~\ref{tab:general_notation} collects the notation used in the general model. The table also clarifies the distinction between the physical network $G$, the set of monitored assets $\Aset$, and the set of candidate projects $\Cset$. These sets may overlap in a road application, where a measured pavement segment can be associated with a network edge, but they are not identical in general. A condition record may refer to only part of a physical link, and one project may contain several records or assets.

\begin{table}[t]
\centering
\caption{Notation for the general disruption-aware maintenance framework.}
\label{tab:general_notation}
\begin{tabular}{L{0.22\linewidth}L{0.70\linewidth}}
\toprule
Symbol & Interpretation \\
\midrule
$G=(V,E)$ & Physical service network with node set $V$ and link set $E$ \\
$\Aset$, $a$ & Monitored asset set and an individual asset \\
$z_a$, $y_a$ & Condition vector and location of asset $a$ \\
$r_a$ & Maintenance-need score produced by the condition module \\
$\Aset^{\mathrm{cand}}$ & Assets retained as candidates after thresholding or ranking \\
$\Gamma$, $\eta$ & Project-generation operator and its parameters \\
$\Cset$, $\Aset_c$ & Candidate-project set and assets included in project $c$ \\
$k_c$, $\tau_c$ & Project cost and intervention duration \\
$M_c$, $D_c$ & Maintenance-benefit measure and service-disruption measure \\
$u$, $q$ & Asset capacities or availability states and service demand \\
$I_c$ & Intervention operator associated with project $c$ \\
$\Phi$ & Domain-specific service-flow or operating-state model \\
$L$ & Loss function comparing baseline and intervention states \\
$x_c$ & Binary decision indicating whether project $c$ is selected \\
$B$, $H$ & Available budget and construction-resource limit \\
$\alpha$, $\lambda$ & Weights assigned to maintenance benefit and disruption \\
\bottomrule
\end{tabular}
\end{table}

\subsection{Condition assessment}

The condition module maps measurements to a maintenance-need score,
\begin{equation}
  r_a=f_\theta(z_a), \qquad 0\leq r_a\leq 1,
  \label{eq:condition_score}
\end{equation}
and identifies candidate assets through a threshold or ranking rule,
\begin{equation}
  \Aset^{\mathrm{cand}}=\{a\in\Aset:r_a\geq r_{\min}\}.
  \label{eq:candidate_assets}
\end{equation}
The interpretation of $r_a$ follows the estimator. A calibrated supervised model may produce a probability. An unsupervised anomaly detector produces a score and should not be described as a failure probability without a separate calibration step.

The threshold $r_{\min}$ is not merely a statistical tuning parameter. It controls the assets visible to the downstream planning problem and can change the number, shape, and cost of the projects generated by $\Gamma$. A high threshold gives a compact set of urgent candidates but may fragment a continuous maintenance section. A lower threshold gives more spatial continuity at the cost of including assets with weaker evidence of need. For this reason, condition-model evaluation should be accompanied by an analysis of the resulting project set rather than reported only through asset-level predictive accuracy.

Condition uncertainty can be carried forward in several ways. A simple deterministic implementation uses the point estimate $r_a$. A scenario implementation draws $r_a^{(s)}$ from a predictive or bootstrap distribution and reruns project generation. The latter is more demanding because uncertainty may change not only $M_c$ but also membership of $\Cset$. Treating the candidate set as fixed while varying only the objective coefficients understates this source of decision uncertainty.

\subsection{Endogenous project formation}

Individual flagged assets are not necessarily implementable maintenance units. A project-generation operator $\Gamma$ groups them according to spatial continuity, network topology, and construction rules:
\begin{equation}
  \Cset=\Gamma\!\left(\{(a,y_a,r_a):a\in\Aset^{\mathrm{cand}}\};\eta\right),
  \label{eq:project_generation}
\end{equation}
where $\eta$ contains project-formation parameters. With DBSCAN, for example, $a$ is a core observation when
\begin{equation}
  N_\varepsilon(a)=\{b\in\Aset^{\mathrm{cand}}:d(y_a,y_b)\leq\varepsilon\},
  \qquad |N_\varepsilon(a)|\geq m.
\end{equation}
For linear assets, chainage or network distance is preferable to Euclidean distance when it is available. The project-generation parameters are planning assumptions and must be included in sensitivity analysis.

Project formation can be constrained by practical rules that are not contained in condition data. Minimum and maximum project length, access requirements, treatment compatibility, administrative boundaries, and mobilization logic are examples. These rules can be represented within $\Gamma$ or applied as a feasibility filter after clustering. Keeping them outside the portfolio optimizer is often useful: the optimizer then chooses among interventions that can actually be delivered, rather than constructing spatially scattered bundles solely because they fit the budget.

The endogenous project set also creates a useful ablation. Let $\Cset^{\mathrm{pres}}$ be a prescribed list prepared independently by an agency and $\Cset^{\mathrm{data}}$ the set generated from condition data. Solving the same service-loss and portfolio modules for both sets separates the value of project generation from the value of disruption modelling. Without this comparison, changes in the final portfolio may be wrongly attributed to the optimizer when they were caused upstream by the candidate definition.

\subsection{Project benefit and cost}

A simple condition-derived project score is
\begin{equation}
  M_c=\sum_{a\in\Aset_c}w_a r_a,
  \label{eq:project_benefit}
\end{equation}
where $w_a$ can represent asset length, service importance, or another documented weight. If deterioration and treatment-effect data are available, $M_c$ can instead represent expected deterioration avoided, expected risk reduction, or service life restored. We refer to Eq.~\eqref{eq:project_benefit} as a benefit proxy because it combines maintenance need and project size; it is not a causal treatment effect.

Maintenance need and intervention benefit should remain separate conceptually. The first describes evidence that an asset requires attention. The second describes the consequence of completing a specified treatment. They coincide only under strong assumptions, for example when all assets receive the same effective treatment and the condition score is proportional to avoided loss. When several treatments are available, the project index can be expanded to $(c,m)$, where $m$ denotes a treatment option with its own cost, duration, capacity reduction, and expected benefit. Constraints then prevent incompatible treatments from being selected for the same assets.

Criteria expressed in different units require an explicit scaling convention. For a fixed candidate set, min--max scaling gives
\begin{equation}
  \widetilde M_c=\frac{M_c-M_{\min}}{M_{\max}-M_{\min}+\epsilon_0},
  \qquad
  \widetilde D_c=\frac{D_c-D_{\min}}{D_{\max}-D_{\min}+\epsilon_0}.
  \label{eq:normalization}
\end{equation}
Reference-value or median scaling can be preferable when new projects will be added later, because min--max values change whenever the extremes change. Whatever convention is used, weights such as $\lambda$ are conditional on that convention and should not be transferred between studies without rescaling.

\subsection{Counterfactual service loss}

Let $u$ denote asset capacities or availability states, $q$ service demand, and $\Phi$ the domain-specific service-flow model. The baseline state is
\begin{equation}
  s^0=\Phi(G,u,q).
\end{equation}
Project $c$ acts on the system through an intervention operator $I_c$,
\begin{equation}
  u^{(c)}=I_c(u), \qquad s^{(c)}=\Phi(G,u^{(c)},q).
\end{equation}
The corresponding duration-weighted disruption is
\begin{equation}
  D_c=\tau_c L(s^0,s^{(c)}),
  \label{eq:general_disruption}
\end{equation}
where $L$ measures loss of service. This construction makes disruption an outcome of project location, network structure, demand, and the intervention scenario. It also separates the act of taking an asset out of service, represented by $I_c$, from the system response, represented by $\Phi$.

The intervention operator must describe more than location when service consequences depend on treatment. A complete scenario may specify residual capacity, directionality, operating restrictions, start time, and duration. In a road network, for example, full closure, single-lane operation, and a speed reduction can produce different responses at the same workzone. In a water network, isolation and restricted flow are likewise distinct. Writing these assumptions through $I_c$ prevents them from being hidden in the loss function.

The loss function should match the decision context and the available service model. It can aggregate user delay, unserved demand, pressure deficits, energy not supplied, load shedding, or latency. If demand is heterogeneous, the general form can be written
\begin{equation}
  L(s^0,s^{(c)})=\sum_{j\in\mathcal{J}}\omega_j
  \ell_j(s^0,s^{(c)}),
  \label{eq:weighted_loss}
\end{equation}
where $j$ indexes users, OD movements, demand nodes, or customer classes. The weights $\omega_j$ may represent demand, criticality, or equity priorities. Such weights carry a policy interpretation and should not be introduced only to make numerical magnitudes convenient.

Baseline consistency is essential. All project scenarios should be compared against the same demand realization, network snapshot, operating assumptions, and loss definition. Otherwise, the difference attributed to project location may be contaminated by differences in scenario construction. When demand changes by time of day or season, the comparison can be repeated over a common set of operating scenarios and aggregated only after each project has been evaluated under the same scenarios.

\subsection{Portfolio selection and switching}

For an additive single-period implementation, normalized benefit and disruption can be combined as
\begin{align}
\max_{x}\quad & \sum_{c\in\Cset}\left(\alpha\widetilde M_c-\lambda\widetilde D_c\right)x_c
  \label{eq:general_portfolio}\\
\text{s.t.}\quad
&\sum_{c\in\Cset}k_cx_c\leq B, \nonumber\\
&x_c\in\{0,1\}, \qquad c\in\Cset, \nonumber\\
&x_c+x_d\leq 1, \qquad (c,d)\in\mathcal{O}, \nonumber\\
&\sum_{c\in\Cset}h_cx_c\leq H. \nonumber
\end{align}
Here, $\mathcal{O}$ contains overlapping or otherwise incompatible projects, and $H$ bounds a construction resource. Safety-critical projects should normally be represented by an explicit requirement or a deferment-risk term rather than being discarded because their short-term disruption is large. Such additions require defensible safety or deterioration data and are not activated in the Copenhagen pilot.

If minimum service can be computed during a portfolio intervention, a system constraint may be added:
\begin{equation}
  S(x)\geq S_{\min},
  \label{eq:minimum_service}
\end{equation}
where $S(x)$ is a domain-specific service indicator. This constraint is different from a disruption penalty. The penalty allows service loss when it is compensated by maintenance benefit, whereas Eq.~\eqref{eq:minimum_service} excludes portfolios below an operationally acceptable level.

Critical projects create the opposite concern. A disruption-averse objective can postpone an asset precisely because it occupies an important network position. Let $R_c^{\mathrm{def}}$ denote the expected consequence of deferring project $c$. A formulation that makes the tension explicit is
\begin{align}
\max_{x\in\Xset}\quad
&\alpha M(x)-\lambda D(x)-\mu K(x)-\gamma R^{\mathrm{def}}(x),
\label{eq:deferment_formulation}\\
R^{\mathrm{def}}(x)=
&\sum_{c\in\Cset}R_c^{\mathrm{def}}(1-x_c),
\qquad K(x)\leq B,\quad S(x)\geq S_{\min}. \nonumber
\end{align}
This is a conceptual formulation rather than a recommendation to include every term in every application. Cost need not also be subtracted when it is already a hard budget constraint unless $\mu K(x)$ has a separate economic meaning. Similarly, deferment risk should be included only when its probability and consequence can be defended.

The additive form assumes that each project has the same disruption regardless of the rest of the portfolio. When works occur simultaneously, the more complete quantity is
\begin{equation}
  D(x)=L\!\left[\Phi(G,u,q),\Phi(G,u(x),q)\right].
  \label{eq:portfolio_disruption}
\end{equation}
A second-order approximation introduces pairwise terms $D_{cd}x_cx_d$, where
\begin{equation}
  D_{cd}=D(e_c+e_d)-D_c-D_d.
\end{equation}
Positive values indicate amplification; negative values may indicate coordination benefits. Because the present experiments evaluate projects separately, Eq.~\eqref{eq:portfolio_disruption} remains an extension rather than an empirical claim.

The central comparison is between the condition-and-cost portfolio $C_0(B)$ and a disruption-aware portfolio $C_\lambda(B)$. Their difference can be summarized by the Jaccard switching measure
\begin{equation}
  \mathrm{Switch}(B,\lambda)
  =1-\frac{|C_0(B)\cap C_\lambda(B)|}{|C_0(B)\cup C_\lambda(B)|}.
  \label{eq:switching}
\end{equation}
A value of zero means that disruption information does not alter the plan. Larger values identify regions in which the additional system model has a material decision consequence.

Weighted sums are useful for locating switching thresholds, but they may not reveal every non-convex part of a discrete Pareto set. A complementary analysis solves
\begin{equation}
  \max_x\big(M(x),-D(x)\big)
  \qquad \text{s.t.}\quad K(x)\leq B,
  \label{eq:multiobjective}
\end{equation}
or constrains one objective while optimizing the other. The resulting Pareto portfolios show the benefit sacrificed for each reduction in disruption without requiring one preferred value of $\lambda$. The weighted sweep and Pareto analysis serve different purposes: the former identifies preference regimes; the latter displays the attainable decision frontier.

\begin{table}[t]
\centering
\caption{Domain adaptation of the physical modules. The table illustrates compatible interfaces; it does not imply that the same flow equations apply in each domain.}
\label{tab:domain_modules}
\begin{tabular}{L{0.19\linewidth}L{0.23\linewidth}L{0.23\linewidth}L{0.23\linewidth}}
\toprule
Module & Road network & Water network & Power network \\
\midrule
Condition $f_\theta$ & roughness, texture, rutting & leakage, pressure, pipe age & failure history, thermal health \\
Intervention $I_c$ & closure or capacity reduction & isolation or flow restriction & outage or line derating \\
Service model $\Phi$ & routing or traffic assignment & hydraulic flow & power flow \\
Loss $L$ & added travel time or accessibility loss & unmet demand or pressure deficit & energy not supplied or load shedding \\
\bottomrule
\end{tabular}
\end{table}

\subsection{Uncertainty, robustness, and selection stability}

Let $\xi$ collect uncertain condition scores, demand, intervention costs, durations, and residual capacities. If probability distributions are available, a risk-averse formulation is
\begin{equation}
  \max_{x\in\Xset}
  \mathbb{E}_{\xi}\!\left[\alpha M(x,\xi)-\lambda D(x,\xi)\right]
  -\rho\,\operatorname{CVaR}_{\beta}\!\left[\mathcal{L}(x,\xi)\right].
  \label{eq:stochastic_formulation}
\end{equation}
The CVaR term penalizes the upper tail of an application-specific loss $\mathcal{L}$. It is most useful when scenarios represent plausible operating states rather than arbitrary perturbations. If these distributions cannot be supported, a deterministic optimizer followed by Monte Carlo or structured sensitivity analysis gives a more transparent account of uncertainty than an elaborate stochastic model with speculative inputs.

For scenario set $\Xi$, selection frequency provides a direct stability measure:
\begin{equation}
  \pi_c=\frac{1}{|\Xi|}\sum_{\xi\in\Xi}\mathbb{I}\{x_c^{\star}(\xi)=1\}.
  \label{eq:selection_frequency}
\end{equation}
Project scores can be stable while portfolio selection is unstable if two alternatives lie close to a switching boundary. Conversely, score variance can be appreciable without altering the decision when alternatives are well separated. Reporting both score distributions and $\pi_c$ therefore gives more information than reporting standard deviations alone.

Sensitivity analysis should reflect the module structure. Parameters of $f_\theta$ and the candidate threshold test the condition stage; parameters of $\Gamma$ test project formation; intervention severity and duration test $I_c$; demand and solver assumptions test $\Phi$; and aggregation or valuation choices test $L$. Budget and objective weights are decision inputs rather than numerical nuisance parameters. Keeping these categories separate makes it possible to distinguish modelling instability from intended policy responsiveness.

\subsection{Multi-period planning}

The single-period formulation answers where to intervene under one budget. A multi-period model also decides when. Let $x_{c,t}$ indicate that project $c$ is executed in period $t$, and let condition evolve according to
\begin{equation}
  z_{a,t+1}=F_a(z_{a,t},x_t,\xi_t).
  \label{eq:deterioration}
\end{equation}
A discounted formulation is
\begin{align}
\max\quad &\sum_{t=1}^{T}\delta^{t-1}
\left[\alpha M_t(x_t)-\lambda D_t(x_t)-\mu K_t(x_t)\right],
\label{eq:multiperiod}\\
\text{s.t.}\quad
&\sum_{c\in\Cset}k_{c,t}x_{c,t}\leq B_t, \qquad t=1,\ldots,T, \nonumber\\
&\sum_{t=1}^{T}x_{c,t}\leq 1, \qquad c\in\Cset. \nonumber
\end{align}
This extension is meaningful only if $F_a$ represents deterioration and treatment effects credibly. Otherwise, the additional periods give a false impression of foresight. The Copenhagen study is kept single-period because its contribution concerns the immediate portfolio effect of temporary roadwork disruption, and the available data do not support a validated long-term deterioration transition.

\subsection{Protocol for adaptation to another infrastructure domain}

Adapting the framework is not a matter of relabelling variables. Four checks are required. First, the asset unit used by the condition model must map to an intervention unit that can be delivered. Second, $I_c$ must reproduce the operational effect of maintenance, including residual capacity and duration. Third, $\Phi$ must conserve the relevant physical or service quantities and be validated for the operating regime. Fourth, $L$ must express a consequence that decision makers can interpret.

The common interface makes the adaptation testable. Given project $c$, every implementation must accept a baseline state and return an intervention state and a service loss. Unit tests can check that zero intervention gives zero loss, more severe interventions do not improve service without a documented mechanism, and projects outside the relevant flow paths have limited effects. A cross-domain benchmark would then compare whether the same project-generation and portfolio routines can operate after the physical modules are replaced, rather than claiming transferability from notation alone.

\begin{algorithm}[t]
\caption{Generic disruption-aware maintenance planning}
\label{alg:general}
\begin{algorithmic}[1]
\Require Network $G$; condition data; service demand or proxies; budget $B$; project-generation parameters $\eta$; intervention scenarios
\State Estimate $r_a=f_\theta(z_a)$ for every asset
\State Form $\Aset^{\mathrm{cand}}$ and generate $\Cset$ with $\Gamma$
\State Estimate $k_c$ and $M_c$ for each $c\in\Cset$
\State Simulate the baseline state $s^0=\Phi(G,u,q)$
\For{each project $c\in\Cset$}
  \State Apply $I_c$, simulate $s^{(c)}$, and calculate $D_c=\tau_cL(s^0,s^{(c)})$
\EndFor
\State Solve the portfolio problem over budgets and disruption preferences
\State Compare $C_0(B)$ and $C_\lambda(B)$ and examine uncertainty and parameter sensitivity
\State \Return Project scores, portfolios, Pareto trade-offs, and switching regimes
\end{algorithmic}
\end{algorithm}

\section{Specialization to the Copenhagen Road Network}

\subsection{Condition-derived work packages}

The road application uses LiRA features such as left and right IRI, macrotexture, and rutting to estimate a segment-level maintenance score $p_s$. Segments above the adopted threshold are grouped by DBSCAN. For cluster $c$ with segment set $\mathcal{S}_c$, the cost and benefit proxies are
\begin{align}
  K_c &= \sum_{s\in\mathcal{S}_c}k_s,\\
  R_c &= |\mathcal{S}_c|\frac{\bar p_c}{\sum_{j\in\Cset}\bar p_j},
  \qquad
  \bar p_c=\frac{1}{|\mathcal{S}_c|}\sum_{s\in\mathcal{S}_c}p_s.
  \label{eq:road_benefit}
\end{align}
Thus, $R_c$ is a dimensionless priority score that increases with the number of segments and their relative maintenance need.

The maintenance model is used as a screening stage rather than an engineering diagnosis. With a classification threshold of 0.2, the retained Random Forest run achieved 95.34\% accuracy, 42.16\% precision, 100.00\% recall, and an F1 score of 59.32\% on held-out corridor data. The high recall intentionally produces a broad candidate set; the more modest precision means that the predicted candidates should be reviewed before works are commissioned. In the present workflow, the predictions support relative prioritization and project formation. They do not replace inspection or assert that every flagged segment has failed.

The cluster cost $K_c$ aggregates the segment-level intervention estimates already produced by the condition-based pipeline. Mobilization or fixed project costs could be added when such estimates are available. Their omission can favour small dispersed projects, whereas an unrealistically large fixed cost can favour excessive bundling. This is another reason to treat the project-generation and costing modules as connected but separately auditable steps.

\begin{figure}[t]
  \centering
  \includegraphics[width=\linewidth]{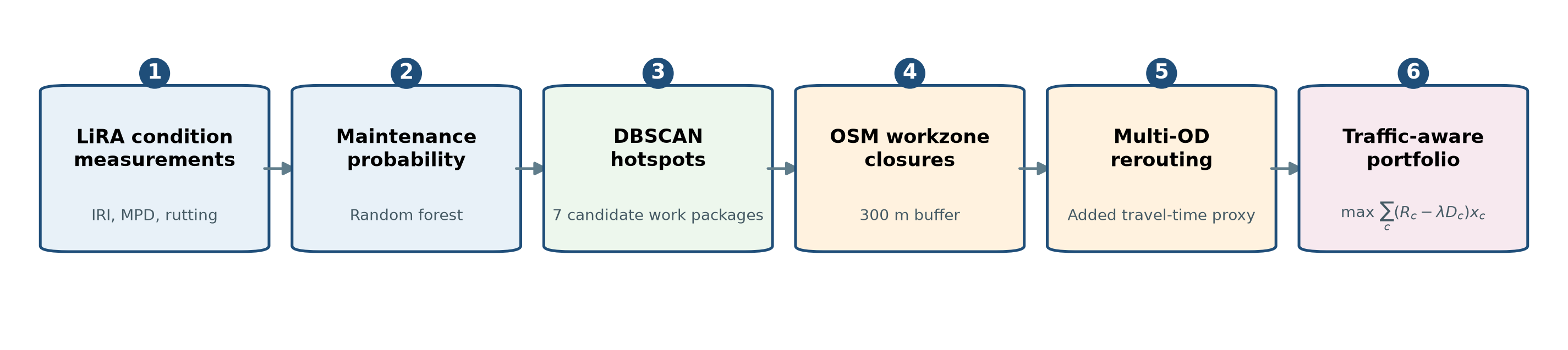}
  \caption{Implementation workflow for the Copenhagen specialization. The road-specific condition, workzone, routing, and delay-proxy stages instantiate the general interfaces in Fig.~\ref{fig:general_architecture}.}
  \label{fig:road_workflow}
\end{figure}

\begin{figure}[t]
  \centering
  \includegraphics[width=0.9\linewidth]{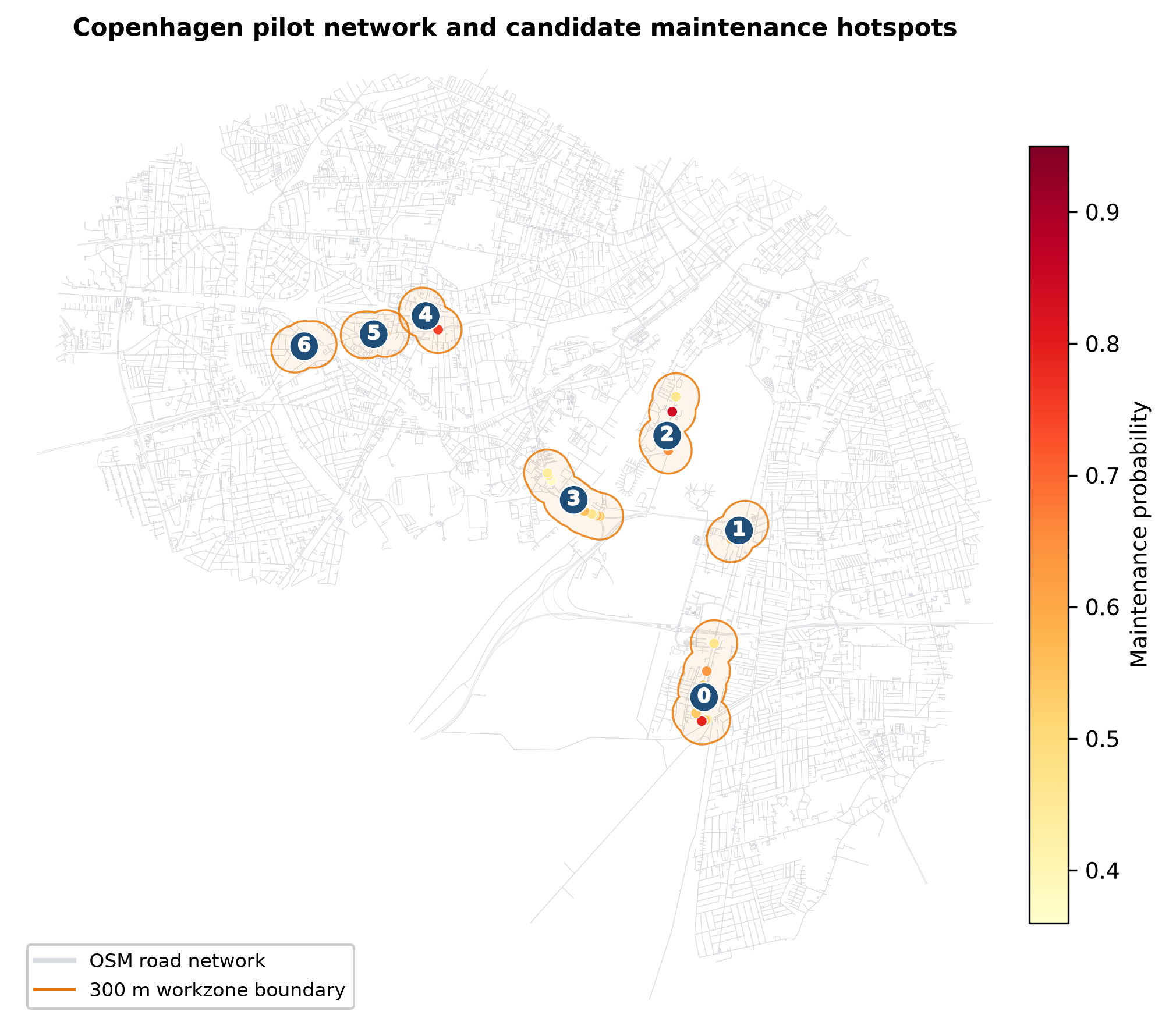}
  \caption{Copenhagen study area and the seven condition-derived maintenance hotspots used as candidate workzones.}
  \label{fig:study_area}
\end{figure}

\subsection{Road intervention and routing model}

\subsubsection{Network extraction and edge travel times}

Let $\mathcal{G}=(\mathcal{V},\mathcal{E})$ be the directed drivable graph extracted from OSM. Each edge has geometry $\gamma_e$ and free-flow travel time $t_e^0$, computed from length and an observed or road-class-imputed speed. A project is represented by a buffered workzone
\begin{equation}
  \Omega_c=\mathrm{buffer}\left(\{y_s:s\in\mathcal{S}_c\},r\right),
\end{equation}
with affected edge set
\begin{equation}
  \mathcal{E}_c=\{e\in\mathcal{E}:\gamma_e\cap\Omega_c\neq\varnothing\}.
\end{equation}
The baseline intervention scenario removes these edges. Partial lane closures could instead be represented by modified capacity or travel-time functions, but those data are not available here.

The extraction region follows the LiRA corridors rather than an axis-aligned bounding box. Corridor geometry is buffered by $r_{\mathrm{net}}=\SI{3000}{m}$, and the OSM query includes major and local drivable road classes within the resulting polygon. The buffer retains alternative roads that may serve as detours without downloading a much larger metropolitan network unrelated to the observed corridors. Network and LiRA geometries are projected to a metric coordinate system before applying buffers and intersection tests.

For edge $e$, travel time is calculated from length $L_e$ and speed $v_e$ as
\begin{equation}
  t_e^0=\frac{L_e}{v_e}.
  \label{eq:edge_time}
\end{equation}
The OSM \texttt{maxspeed} tag is used when available; otherwise, $v_e$ is imputed from the \texttt{highway} class. This preserves a transparent free-flow metric, but it does not capture intersection delay, congestion, or queue spillback. The same $t_e^0$ values are used in baseline and closure scenarios so that differences arise from the intervention rather than from changing edge-weight assumptions.

\subsubsection{Workzone construction}

The \SI{300}{m} baseline buffer is a geometric approximation of the area affected by a project. It may remove parallel or crossing links that would remain open under a detailed traffic-management plan. Conversely, a narrow geometric buffer can miss upstream effects or construction access requirements. We therefore regard the radius as an intervention-scenario parameter, not a physical estimate obtained from the LiRA data. Its tested range of 200--\SI{500}{m} is intended to show whether the portfolio conclusion depends on this representation.

Every cluster is first evaluated as a stand-alone closure. This supplies comparable project scores and is consistent with the additive empirical portfolio model. If two selected projects were executed concurrently, the union $\mathcal{E}_c\cup\mathcal{E}_d$ would need to be removed and the OD set rerouted again to measure their interaction. The present results do not assume that the sum of two stand-alone scores is an accurate prediction of simultaneous traffic impact.

\subsubsection{Construction of the global OD set}

To avoid relying on one illustrative trip, grid centroids over the corridor neighbourhood are mapped to their nearest OSM nodes and used to construct a global OD set $\Pset$. For each $(o,d)\in\Pset$, the baseline shortest path $\pi^0_{od}$ and travel time $T^0_{od}$ are cached. Only OD pairs whose baseline paths intersect the closure are exposed to project $c$:
\begin{equation}
  \Pset_c^\star=\{(o,d)\in\Pset:\pi^0_{od}\cap\mathcal{E}_c\neq\varnothing\}.
  \label{eq:relevant_od}
\end{equation}

Let $\Omega_{\mathrm{net}}$ denote the corridor-neighbourhood polygon and $h$ the grid size. Centroids $z_m\in\Omega_{\mathrm{net}}$ are mapped to their nearest graph nodes,
\begin{equation}
  v_m=\operatorname{NN}(z_m), \qquad
  \mathcal{V}_{\mathrm{grid}}=\operatorname{unique}\{v_m\}.
  \label{eq:grid_nodes}
\end{equation}
Candidate pairs are drawn from $\mathcal{V}_{\mathrm{grid}}\times\mathcal{V}_{\mathrm{grid}}$ with different endpoints and a minimum Euclidean separation $d_{\min}$. The common global pool matters: sampling a different OD set around each cluster would mix differences in project consequence with differences in the trips used for evaluation. Relevance filtering in Eq.~\eqref{eq:relevant_od} is applied only after the shared baseline pool is constructed.

The grid is a spatial coverage device, not an estimate of travel demand. Mapping centroids to nearby nodes can create duplicates, especially where the drivable graph is sparse; duplicates are removed before OD pairs are formed. The minimum separation removes short local movements that provide little information about corridor-level rerouting. Both $h$ and $d_{\min}$ affect the population of possible paths and should be reconsidered for a study area of a different scale.

\begin{figure}[t]
  \centering
  \includegraphics[width=0.82\linewidth]{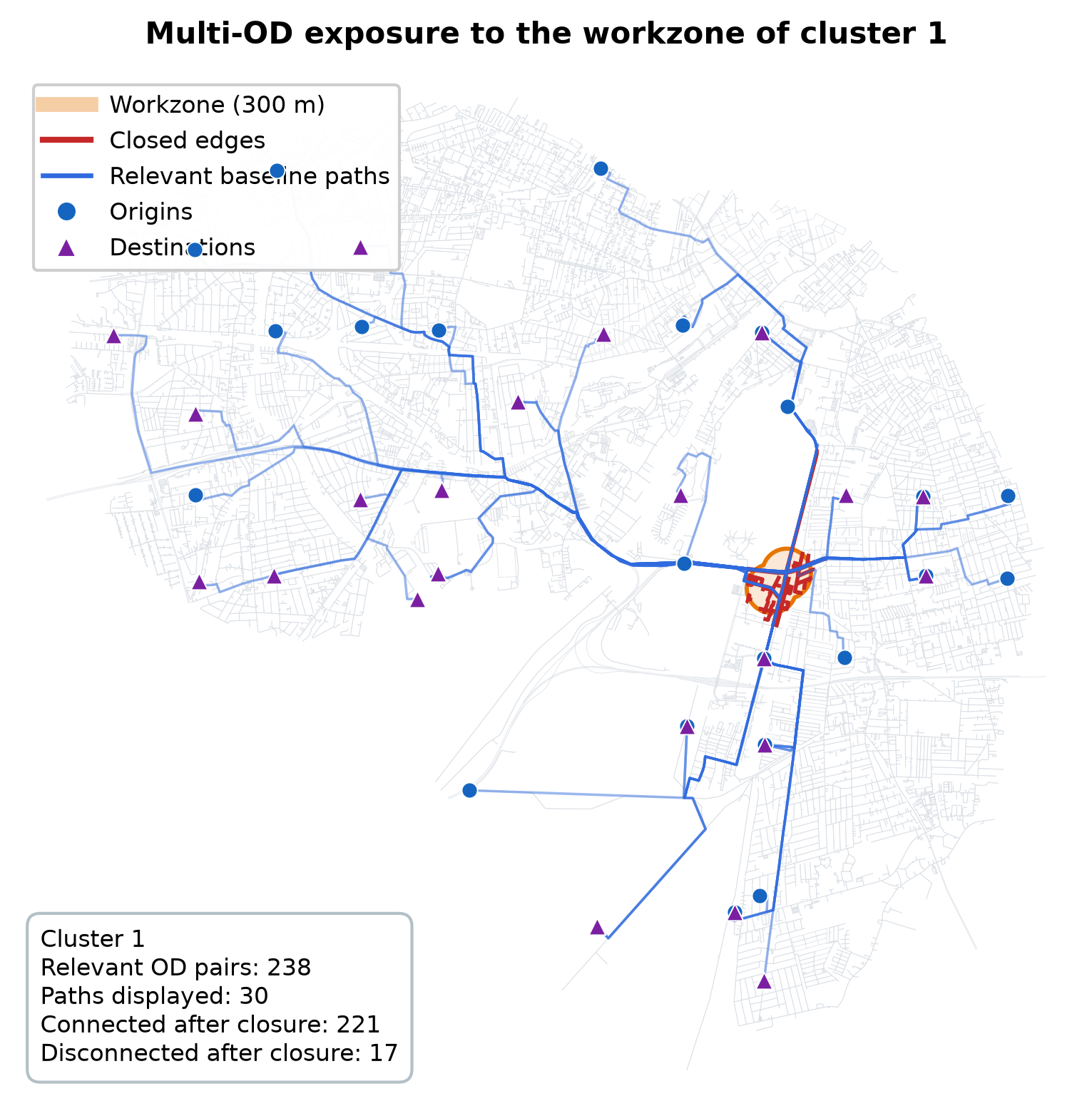}
  \caption{Relevant OD exposure for cluster~1. The displayed paths are a subset of the baseline routes that intersect the workzone; all relevant pairs are retained in the calculation.}
  \label{fig:relevant_od}
\end{figure}

\subsubsection{Rerouting, disconnection, and demand proxy}

After removing $\mathcal{E}_c$, the shortest-path time $T^{(c)}_{od}$ is recomputed. If no directed path remains, the screening model assigns $T^{(c)}_{od}=\alpha T^0_{od}$, where $\alpha>1$. The resulting added time is
\begin{equation}
  \Delta T^{(c)}_{od}=\max\{0,T^{(c)}_{od}-T^0_{od}\}.
\end{equation}
The penalty records a disconnected case without pretending to predict its realized travel time. It is therefore varied in the sensitivity analysis and is reported separately from ordinary detours.

Some apparent disconnections occur because an origin or destination is located inside the workzone and all of its incident edges are removed. To distinguish these endpoint effects from a network cut, a diagnostic subset requires both endpoints to lie outside the workzone and at least $\delta_{\mathrm{ext}}$ from its boundary:
\begin{align}
\Pset_c^{\mathrm{disc,ext}}(\delta_{\mathrm{ext}})=
\{(o,d)\in\Pset_c^\star:\;&
\operatorname{dist}(o,\Omega_c)\geq\delta_{\mathrm{ext}},\nonumber\\
&\operatorname{dist}(d,\Omega_c)\geq\delta_{\mathrm{ext}},
\quad \Pi_{od}(\mathcal{G}_c)=\varnothing\}.
\label{eq:external_disconnection}
\end{align}
The illustration uses $\delta_{\mathrm{ext}}=\SI{100}{m}$. This diagnostic does not change the baseline score; it explains whether no-path contributions are caused by endpoint placement or by the directed network after closure.

\begin{figure}[t]
  \centering
  \includegraphics[width=\linewidth]{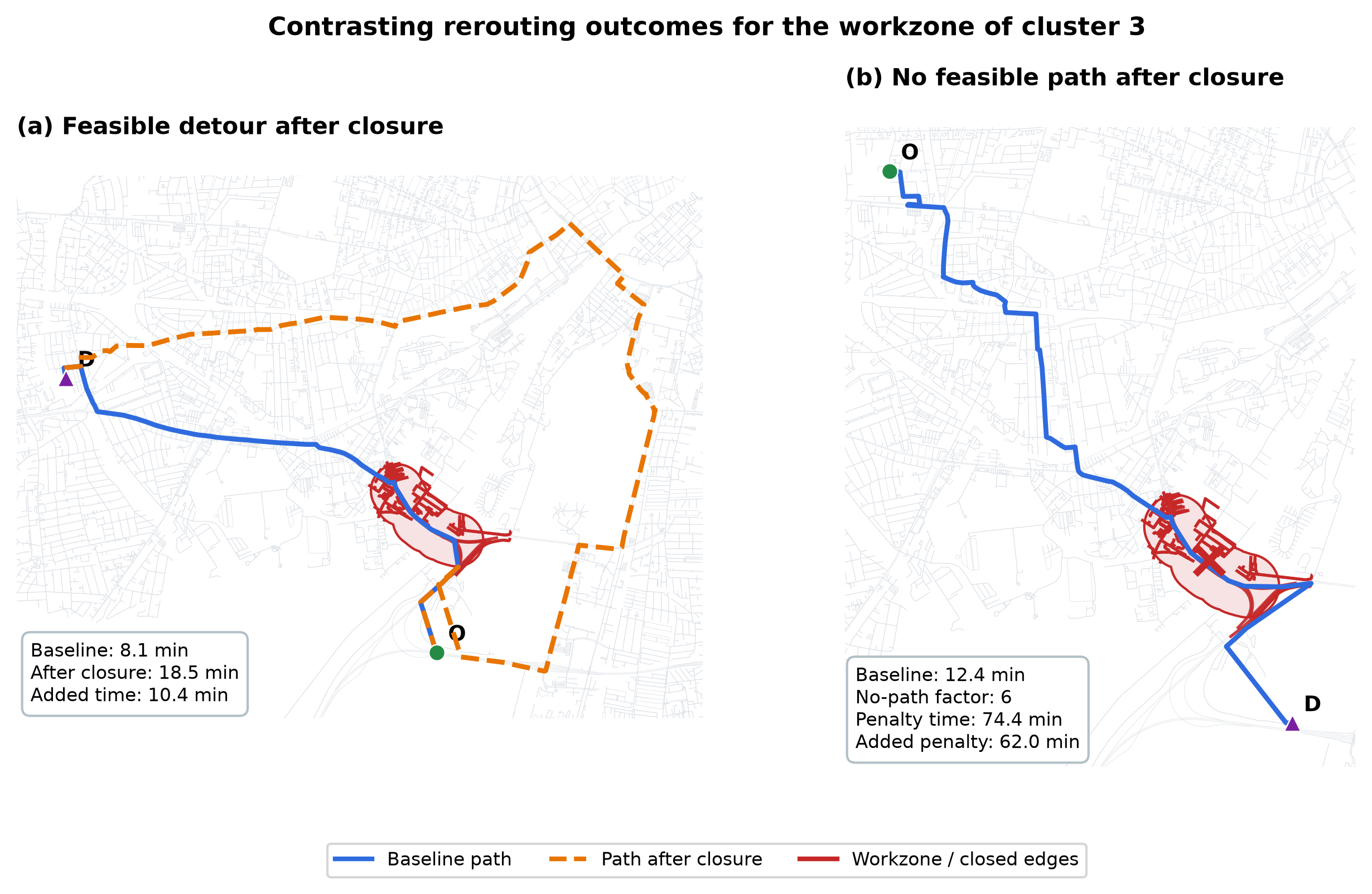}
  \caption{Two outcomes for OD pairs exposed to the cluster~3 closure: a feasible detour and an external-endpoint disconnection. The displayed time in the disconnected case is the soft penalty $\alpha T^0_{od}$, not an observed travel time.}
  \label{fig:closure_outcomes}
\end{figure}

The 75th percentile summarizes the added times of the exposed trips,
\begin{equation}
  \Delta\bar T_c=Q_{0.75}\left(\{\Delta T^{(c)}_{od}:(o,d)\in\Pset_c^\star\}\right).
\end{equation}
Because observed OD demand is unavailable, OSM road class and lane count provide an edge-demand proxy $q_e$. Let $Q_c$ denote the mean proxy on the workzone boundary. The road-specific disruption score is
\begin{equation}
  D_c=Q_c\Delta\bar T_c.
  \label{eq:road_disruption}
\end{equation}
Project-specific intervention durations are not available, so the pilot compares a common standardized intervention window and omits the common duration factor. Accordingly, $D_c$ is suitable for screening and relative comparison, but its absolute value is not calibrated vehicle-hours.

Boundary edges are used for $Q_c$ rather than all removed edges. Averaging across every intersected edge would make the score increase mechanically with the density of mapped links inside the polygon, even if many are short residential fragments. The boundary statistic is intended to represent the importance of movements entering or leaving the workzone. It remains a proxy: OSM class and lanes indicate relative road function but do not measure the number of affected users.

\begin{algorithm}[t]
\caption{Road-specific multi-OD disruption screening}
\label{alg:road_disruption}
\begin{algorithmic}[1]
\Require OSM graph $\mathcal{G}$ with $t_e^0$; project $c$; global OD set $\Pset$; radius $r$; no-path factor $\alpha$
\State Construct $\Omega_c$ and affected edges $\mathcal{E}_c$
\State Retrieve cached $(\pi^0_{od},T^0_{od})$ for every valid $(o,d)\in\Pset$
\State Form $\Pset_c^\star$ from paths intersecting $\mathcal{E}_c$
\State Remove $\mathcal{E}_c$ to obtain $\mathcal{G}_c$
\For{each $(o,d)\in\Pset_c^\star$}
  \State Compute $T^{(c)}_{od}$ on $\mathcal{G}_c$
  \If{no directed path exists}
    \State Set $T^{(c)}_{od}\gets\alpha T^0_{od}$ and record a disconnection
  \EndIf
  \State Store $\Delta T^{(c)}_{od}=\max(0,T^{(c)}_{od}-T^0_{od})$
\EndFor
\State Calculate $\Delta\bar T_c=Q_{0.75}(\{\Delta T^{(c)}_{od}\})$
\State Calculate boundary-demand proxy $Q_c$ and return $D_c=Q_c\Delta\bar T_c$
\end{algorithmic}
\end{algorithm}

\subsection{Empirical portfolio model and experiment design}

For direct consistency with the previously computed road results, the empirical model uses
\begin{align}
\max_{x\in\{0,1\}^{|\Cset|}}\quad &\sum_{c\in\Cset}R_cx_c-\lambda\sum_{c\in\Cset}D_cx_c
\label{eq:empirical_objective}\\
\text{s.t.}\quad &\sum_{c\in\Cset}K_cx_c\leq B.
\label{eq:empirical_budget}
\end{align}
The seven-project instance is solved by exhaustive enumeration. We compare $\lambda=0$ with
\begin{equation}
  \lambda_{\mathrm{auto}}=\frac{\mathrm{median}(R_c)}{\mathrm{median}(D_c)}
\end{equation}
and a wider grid of disruption preferences. The automatic value is a scale reference, not a normative policy choice.

The baseline OSM graph contains 17{,}481 nodes and 39{,}529 directed edges. Workzones use a \SI{300}{m} buffer. The grid supplies 85 unique network nodes and 800 sampled OD pairs, of which 737 have a valid baseline path. The robustness study resamples 800 OD pairs 30 times from the finite universe of valid grid pairs. Additional tests vary OD sample size, $\alpha$, workzone radius, aggregation operator, budget, and $\lambda/\lambda_{\mathrm{auto}}$.

\begin{table}[t]
\centering
\caption{Baseline parameters for the Copenhagen road-network experiment.}
\label{tab:simulation_parameters_v2}
\begin{tabular}{lll}
\toprule
Parameter & Value & Role in the experiment \\
\midrule
$r_{\mathrm{net}}$ & \SI{3000}{m} & Corridor-neighbourhood buffer \\
$r$ & \SI{300}{m} & Workzone closure buffer \\
$h$ & \SI{1}{km} & Grid cell size \\
$d_{\min}$ & \SI{4}{km} & Minimum OD separation \\
$|\Cset|$ & 7 & Candidate hotspot projects \\
$M_{\mathrm{OD}}$ & 800 & Sampled OD pairs \\
Valid baseline paths & 737 & Pairs used in project comparisons \\
$\operatorname{Agg}$ & 75th percentile & Added-time summary \\
$\alpha$ & 6 & No-path penalty factor \\
$B$ & \EUR{100000} & Reference maintenance budget \\
\bottomrule
\end{tabular}
\end{table}

\subsubsection{Robustness and sensitivity protocol}

The 85 unique grid nodes define 4{,}554 ordered OD pairs satisfying the minimum-separation rule; 4{,}503 have a valid baseline path. Baseline and post-closure outcomes are first computed for this finite universe. Thirty samples of 800 pairs are then drawn with replacement, and every $D_c$, $\lambda_{\mathrm{auto}}$, and optimal portfolio is recomputed. We report means, standard deviations, coefficients of variation, rank stability, and project selection frequencies.

OD sample-size convergence is evaluated at $M_{\mathrm{OD}}\in\{200,400,800,1200,1600\}$ with 20 seeds per size. One-factor-at-a-time tests vary $\alpha\in\{2,4,6,8,10\}$, $r\in\{200,300,400,500\}$~m, and the added-time operator among mean, median, 75th percentile, and 90th percentile. The decision map uses budgets from \EUR{50000} to \EUR{200000} and normalized weights $\lambda/\lambda_{\mathrm{auto}}\in\{0,0.25,0.5,1,2,4\}$. The OSM snapshot, grid construction, minimum OD separation, costs, and benefits are held fixed unless they are the factor under examination.

This design separates three questions. Repeated OD samples test stochastic sampling variability. Changes in $\alpha$, $r$, and aggregation test modelling assumptions in the disruption module. Changes in $B$ and $\lambda$ test how the decision responds to resources and preferences. A portfolio that changes with budget is not numerically unstable; a portfolio that changes erratically under minor proxy perturbations would be.

\section{Results}

\subsection{Project-level maintenance and disruption trade-offs}

Table~\ref{tab:cluster_results_v2} shows that disruption is strongly location-dependent. Cluster~0 has the largest score, followed by cluster~2, whereas clusters~5 and 6 have much smaller scores. The number of affected links does not explain this ordering on its own. Exposure of the sampled paths, availability of directed detours, disconnection, and the boundary-demand proxy all contribute to $D_c$.

The \SI{300}{m} buffers intersect between 187 and 451 directed edges, with a median of 327. Cluster~5 intersects 327 edges but has the smallest baseline disruption score, $D_5=12{,}007$. By contrast, cluster~0 reaches $D_0=4{,}375{,}141$. This difference of more than two orders of magnitude illustrates why the number of removed links is not an adequate disruption measure. A closure can intersect many low-exposure links with available alternatives, while a smaller set can affect routes with few directed substitutes or generate disconnection penalties.

The maintenance-benefit ranking is also different from the disruption ranking. Project~3 has the largest benefit score but is only the third-most disruptive project. Project~0 has a high benefit and the largest disruption. Projects~5 and 6 offer more modest benefit but occupy the low-disruption end of the trade-off plot. The portfolio model is therefore not reproducing a single project ordering with a different label; it is combining two criteria that contain distinct spatial information.

\begin{table}[t]
\centering
\caption{Maintenance and disruption indicators for the seven Copenhagen projects. Benefits and disruptions are dimensionless screening quantities; costs are model-based estimates.}
\label{tab:cluster_results_v2}
\begin{tabular}{rrrrr}
\toprule
Project & Segments & Cost $K_c$ (EUR) & Benefit $R_c$ & Disruption $D_c$ \\
\midrule
0 & 10 & 98{,}243 & 1.432 & 4{,}375{,}141 \\
1 & 5  & 40{,}137 & 0.745 & 41{,}371 \\
2 & 9  & 128{,}320 & 1.166 & 1{,}696{,}150 \\
3 & 15 & 30{,}000 & 1.661 & 238{,}343 \\
4 & 5  & 24{,}027 & 0.674 & 27{,}490 \\
5 & 5  & 96{,}483 & 0.881 & 12{,}007 \\
6 & 5  & 79{,}482 & 0.782 & 15{,}224 \\
\bottomrule
\end{tabular}
\end{table}

\begin{figure}[t]
  \centering
  \includegraphics[width=\linewidth]{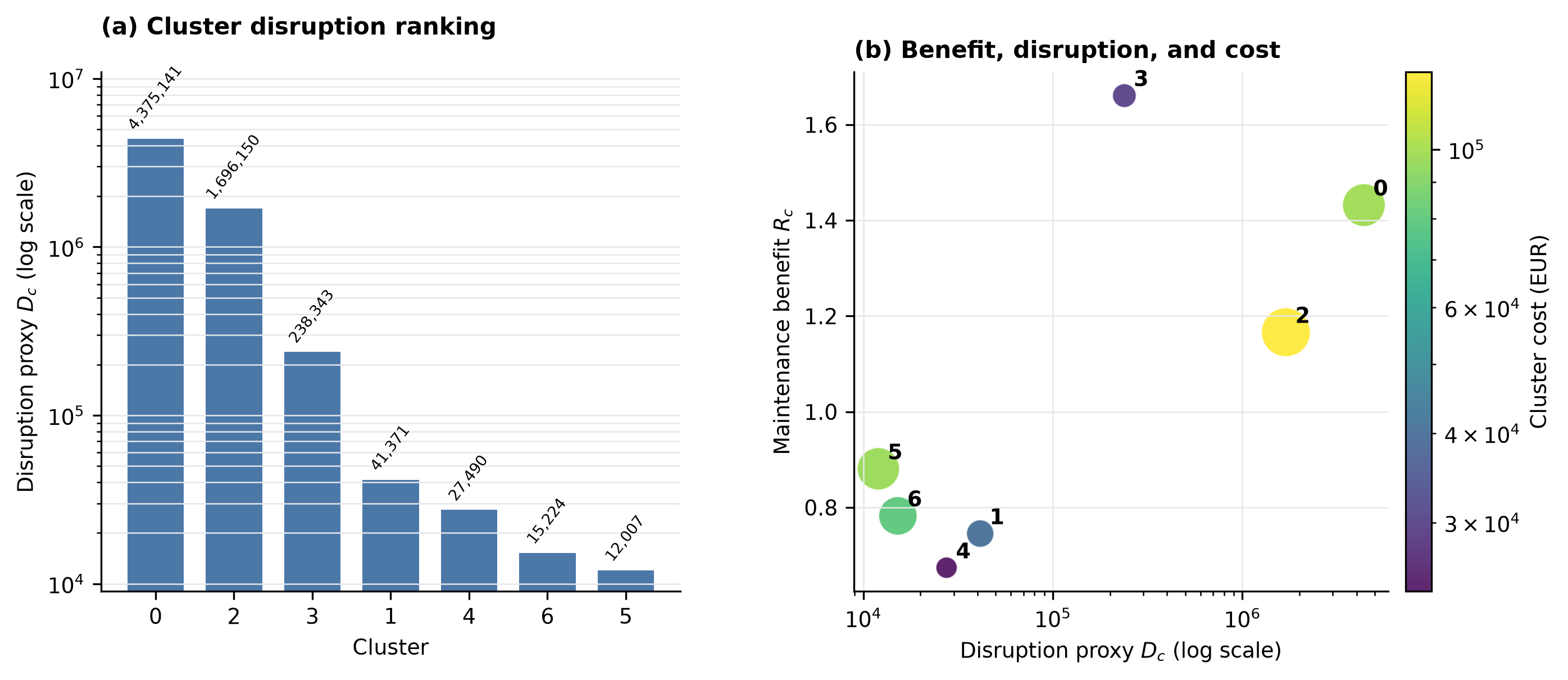}
  \caption{Project-level trade-offs. Disruption spans several orders of magnitude; marker size and colour encode estimated intervention cost.}
  \label{fig:project_tradeoffs}
\end{figure}

\subsection{Portfolio switching}

At $B=\EUR{100000}$, the condition-and-cost model selects projects $\{1,3,4\}$. At $\lambda_{\mathrm{auto}}=2.129\times10^{-5}$, the selected set changes to $\{5\}$. The disruption proxy decreases from 307{,}203 to 12{,}007 (96.1\%), while the benefit proxy decreases from 3.080 to 0.881 (71.4\%). The result is a trade-off, not evidence that either portfolio is universally preferable.

\begin{figure}[t]
  \centering
  \includegraphics[width=\linewidth]{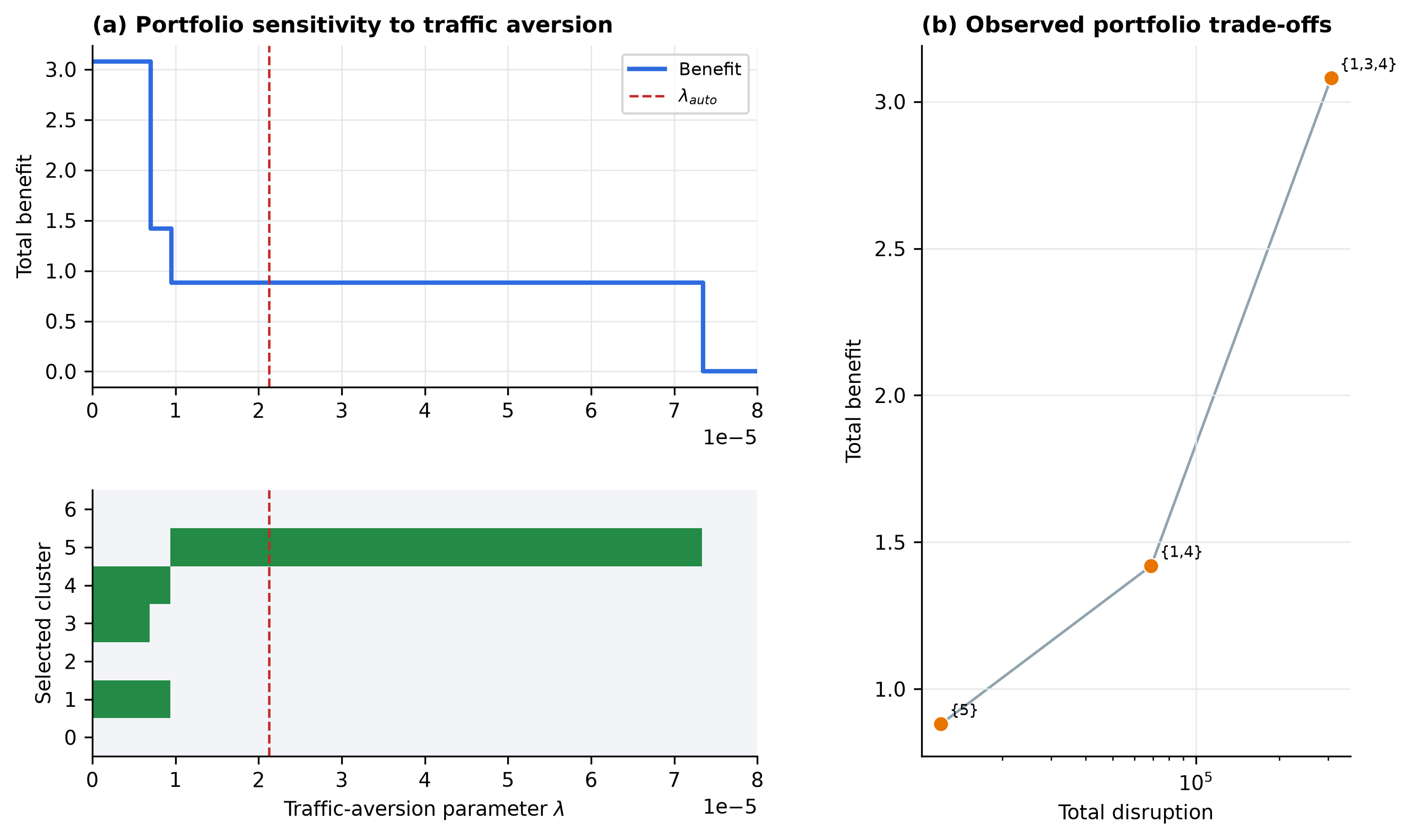}
  \caption{Portfolio response to the disruption-aversion parameter at a fixed budget. The observed breakpoints identify preference regimes in which counterfactual service loss changes the plan.}
  \label{fig:lambda_sensitivity_v2}
\end{figure}

The sweep in Fig.~\ref{fig:lambda_sensitivity_v2} contains intermediate portfolios and, for sufficiently large $\lambda$, the empty set. This behaviour follows from the current formulation: when disruption is penalized but there is no minimum-benefit or safety requirement, postponing every project is feasible. In an operational application, mandatory interventions or deferment risk should be added before interpreting the empty set as an admissible plan.

For interpretation, the isolated-project break-even value
\begin{equation}
  \lambda_c^{\star}=\frac{R_c}{D_c}
  \label{eq:break_even}
\end{equation}
is the weight at which $R_c-\lambda D_c$ becomes zero when project $c$ is considered alone. Table~\ref{tab:break_even} shows a wide range. Projects~0 and 2 become unattractive at small disruption weights because their $D_c$ values are large relative to benefit. Projects~5 and 6 remain attractive much longer. The thresholds do not fully determine the optimal portfolio because projects compete for budget, but they explain the order in which individual projects tend to leave the solution as $\lambda$ increases.

\begin{table}[t]
\centering
\caption{Isolated-project break-even values calculated from the baseline benefit and disruption scores.}
\label{tab:break_even}
\begin{tabular}{rrrr}
\toprule
Project & $R_c$ & $D_c$ & $\lambda_c^{\star}=R_c/D_c$ \\
\midrule
0 & 1.432 & 4{,}375{,}141 & $3.27\times10^{-7}$ \\
1 & 0.745 & 41{,}371 & $1.80\times10^{-5}$ \\
2 & 1.166 & 1{,}696{,}150 & $6.87\times10^{-7}$ \\
3 & 1.661 & 238{,}343 & $6.97\times10^{-6}$ \\
4 & 0.674 & 27{,}490 & $2.45\times10^{-5}$ \\
5 & 0.881 & 12{,}007 & $7.34\times10^{-5}$ \\
6 & 0.782 & 15{,}224 & $5.14\times10^{-5}$ \\
\bottomrule
\end{tabular}
\end{table}

At the reference budget, the Jaccard switching value between $\{1,3,4\}$ and $\{5\}$ is one because the portfolios are disjoint. This is the strongest possible switch under Eq.~\eqref{eq:switching}. It does not mean that the disruption-aware plan dominates: it achieves the lower disruption by accepting a substantial reduction in the current benefit proxy. The result instead establishes that the counterfactual service model has material decision value in this parameter regime.

\subsection{Robustness to OD sampling}

Across 30 independent samples, projects 0, 2, and 3 are respectively the first-, second-, and third-most disruptive in every replicate. Their coefficients of variation are 3.3\%, 6.1\%, and 3.3\%. Projects 5 and 6 have higher relative variation because few sampled paths are exposed to their closures, but their absolute disruption remains far below that of project~0. At $\lambda_{\mathrm{auto}}$, project~5 is selected in 29 replicates and project~6 in one.

The mean number of relevant OD pairs differs considerably across projects. Project~3 affects about 431 pairs per sample, whereas project~2 affects only about 15. Project~2 nevertheless has the second-largest disruption because most of its relevant pairs become disconnected under the hard-closure scenario. Exposure count, conditional detour severity, and disconnection are therefore three separate components of the score. Reporting only the number of affected trips would miss the high conditional consequence of project~2.

Across the 30 runs, $\lambda_{\mathrm{auto}}$ has mean $2.239\times10^{-5}$, standard deviation $0.399\times10^{-5}$, and range $[1.587,3.028]\times10^{-5}$. The automatic scaling is thus itself sample-dependent. Recomputing it within every replicate is preferable to fixing the baseline value, because each run then compares benefit and disruption on its own sampled scale. The 96.7\% selection frequency for project~5 shows that this rescaling usually leads to the same decision, while the single selection of project~6 identifies a nearby low-disruption alternative.

\begin{table}[t]
\centering
\caption{Robustness of disruption scores over 30 independent samples of 800 OD pairs.}
\label{tab:robustness_v2}
\begin{tabular}{rrrrrr}
\toprule
Project & Mean $D_c$ & SD & CV (\%) & Relevant OD & Disconnected OD \\
\midrule
0 & 4{,}386{,}449 & 143{,}732 & 3.3 & 253.5 & 137.9 \\
1 & 40{,}498 & 6{,}923 & 17.1 & 258.5 & 15.6 \\
2 & 1{,}746{,}040 & 107{,}134 & 6.1 & 14.8 & 13.1 \\
3 & 251{,}661 & 8{,}201 & 3.3 & 431.4 & 31.3 \\
4 & 27{,}791 & 2{,}109 & 7.6 & 159.9 & 15.3 \\
5 & 11{,}636 & 2{,}617 & 22.5 & 29.2 & 0.0 \\
6 & 12{,}271 & 3{,}559 & 29.0 & 43.7 & 0.0 \\
\bottomrule
\end{tabular}
\end{table}

\begin{figure}[t]
  \centering
  \includegraphics[width=\linewidth]{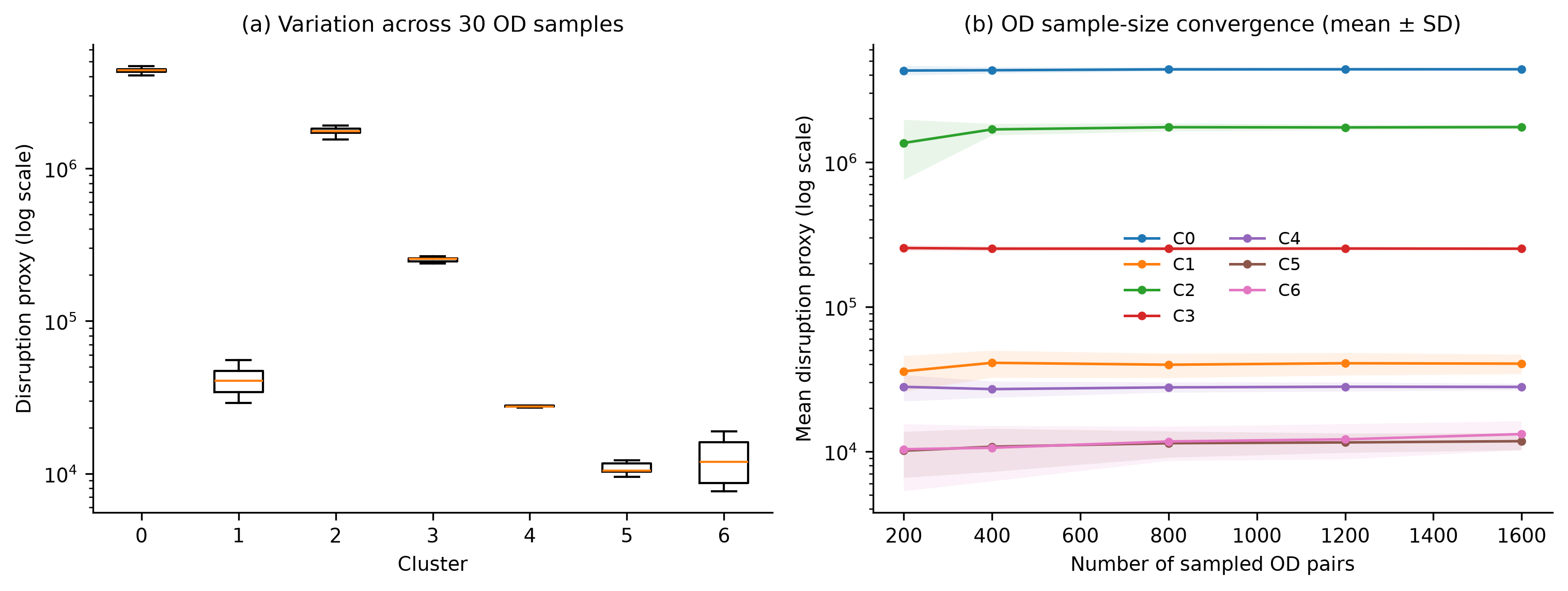}
  \caption{Robustness to OD sampling. Dispersion decreases with sample size, while the high-disruption project ranking is already stable at the baseline size.}
  \label{fig:od_robustness_v2}
\end{figure}

The sample-size experiment provides a second view of stability. Averaged over projects, the CV decreases from 27.0\% at 200 pairs to 18.1\% at 400, 12.5\% at 800, and 9.3\% at 1{,}600. The largest projects stabilize faster because many paths are exposed to their closures. Low-exposure projects require more samples for precise pairwise comparison. The baseline size of 800 is therefore sufficient for the dominant ranking and the main portfolio conclusion, but it should not be taken as universally adequate for every workzone or study area.

\subsection{Sensitivity to modelling and decision assumptions}

The magnitudes of $D_c$ change with the no-path penalty, workzone radius, and aggregation operator, as expected for a proxy-based measure. Larger values of $\alpha$ particularly affect projects with disconnected trips. The response to buffer radius need not be monotone because the polygon changes both network topology and the boundary edges used for $Q_c$.

The largest project score rises from approximately $0.834\times10^6$ at $\alpha=2$ to $7.502\times10^6$ at $\alpha=10$. This change is not evidence that either value predicts actual travel time; it measures how strongly the screening score reacts when loss of connectivity is given a larger planning penalty. Projects without disconnected trips are comparatively insensitive to $\alpha$, which is consistent with the construction of the metric.

Changing the aggregation operator alters which part of the affected-trip distribution drives the result. The median describes a typical exposed trip but can suppress a smaller set of severe effects. The 90th percentile emphasizes upper-tail consequences and increases several project scores. The 75th percentile used in the baseline is a compromise between these interpretations. Because each statistic answers a different decision question, stability of the selected project across all four operators is more informative than selecting one operator solely because it gives a convenient result.

After rescaling $\lambda$ within each scenario, project~5 remains selected at $B=\EUR{100000}$ for every tested penalty, radius, and aggregation operator. In contrast, changing the budget or the relative importance of disruption produces systematic portfolio changes. This distinction is useful: variation under proxy assumptions measures numerical robustness, whereas variation over $B$ and $\lambda$ represents the policy trade-off that the model is intended to expose.

The budget--weight panel also shows that the response is not reducible to ``choose project~5.'' At low disruption aversion, additional budget supports multi-project portfolios with greater total condition benefit. As disruption aversion increases, the selected sets move towards projects~5 and 6 or become empty. These regimes are the main decision output of the analysis. A manager can inspect where the current budget and preference assumptions lie and how far they are from a switching boundary.

\begin{figure}[t]
  \centering
  \includegraphics[width=\linewidth]{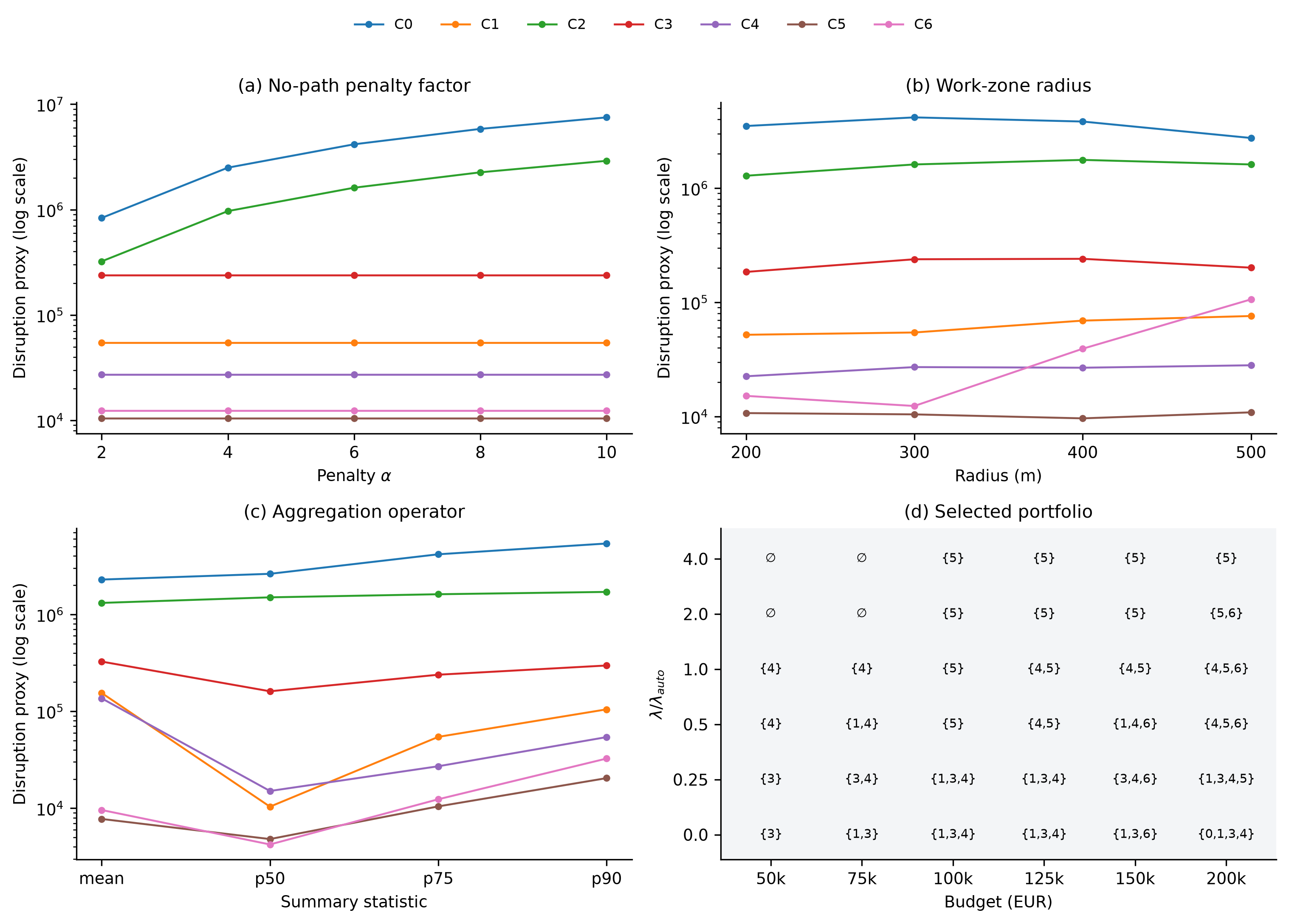}
  \caption{Sensitivity to the no-path penalty, workzone radius, aggregation operator, budget, and normalized disruption aversion. The final panel maps the regimes in which the selected portfolio changes.}
  \label{fig:model_sensitivity_v2}
\end{figure}

\clearpage
\section{Discussion}

\subsection{What the general formulation adds}

The road calculation could be described narrowly as a traffic penalty appended to a knapsack problem. The broader formulation reveals two additional decisions. First, candidate projects are formed from condition observations, so clustering and construction logic influence the feasible choice set. Second, disruption is generated by an intervention and a service model, so it can change when demand, residual capacity, duration, or operating assumptions change. Keeping these stages explicit makes it possible to improve one module without redefining the entire planning problem.

Portfolio switching is also more informative than reporting a single weighted solution. If $C_0(B)=C_\lambda(B)$ over the relevant parameter range, then the service model may improve impact reporting without changing the maintenance decision. If the sets differ, the switching map shows where additional disruption data have decision value. In Copenhagen, the switch is substantial: under the reference budget, the disruption-aware portfolio has no project in common with the condition-and-cost set.

The formulation also makes upstream assumptions visible. Changing the condition threshold or clustering parameters can alter $\Cset$ before optimization begins. Changing the workzone representation alters $I_c$. Changing OD demand or the network model alters $\Phi$, while choosing a percentile or economic valuation alters $L$. A single monolithic ``traffic-aware score'' would conceal these sources of variation. The modular representation makes it possible to state which result comes from which assumption and to improve the weakest module when better data become available.

\subsection{Interpretation of weights and the empty portfolio}

The parameter $\lambda$ should be interpreted as a preference conditional on the units and scaling of $R_c$ and $D_c$. In the Copenhagen implementation, neither quantity is monetary, so $\lambda$ is not a value of travel time or a social-cost coefficient. The automatically scaled value balances median numerical magnitudes and provides a reproducible reference point. It does not reveal an agency's willingness to trade pavement benefit for disruption.

For practical use, one approach is to present several Pareto-efficient portfolios and ask the decision maker to identify acceptable service consequences. Another is to elicit a maximum acceptable disruption and optimize condition benefit subject to that limit. Both are more transparent than treating $\lambda_{\mathrm{auto}}$ as a recommended policy. If future work converts both benefit and disruption to compatible economic units, the weighted objective can be interpreted more directly, but the valuation assumptions would then require their own uncertainty analysis.

The empty portfolio is mathematically correct under Eqs.~\eqref{eq:empirical_objective}--\eqref{eq:empirical_budget}, yet it may be operationally unacceptable. A minimum-benefit constraint, mandatory safety projects, or deferment risk would remove or penalize that outcome. The choice among these mechanisms should follow the agency's rules. Imposing ``select at least one project'' only to prevent an empty plot is less defensible because it does not explain why intervention is required.

\subsection{Transferability and limits of generalization}

The optimization and project-formation interfaces can be retained across domains, but their inputs cannot be transferred without validation. A water application would replace workzone closure and shortest-path routing with pipe isolation and hydraulic simulation. A power application would require line outage or derating scenarios and a power-flow model. Even the meaning of duration and service loss differs by domain. The contribution is therefore a domain-adaptable decision architecture, not a domain-independent physical model.

The present evidence is limited to one road-network application. It demonstrates that condition-derived projects, counterfactual service analysis, and portfolio switching can be connected in practice. It does not establish empirical generalizability to other infrastructures. A useful next validation step would be a controlled water or power benchmark in which the intervention, flow, and loss modules are replaced while the decision interfaces remain unchanged.

A synthetic benchmark can test software modularity, conservation rules, and expected response to controlled outages. An empirical case is still needed to test whether the replacement modules produce credible priorities under real data. These are different standards of evidence. The first supports the claim that the architecture is implementable across domains; the second supports claims about its decision usefulness in a particular domain.

\subsection{Data priorities and operational workflow}

The sensitivity results suggest where additional data would improve the road application most. Observed traffic counts or an OD matrix would replace the OSM-class exposure proxy and allow $D_c$ to be expressed in interpretable traffic units. Workzone plans would replace circular buffers with the actual links, directions, lane restrictions, and construction duration. Time-dependent assignment would then address congestion and queueing rather than only free-flow detours.

These improvements need not be introduced at once. A staged workflow can first use the screening model to identify projects that are consistently high-impact, low-impact, or close to a switching boundary. Detailed traffic analysis can then focus on projects whose modelling uncertainty could change the portfolio. This targeted use of higher-fidelity simulation is more efficient than applying an expensive model to every condition candidate before knowing whether disruption matters to the decision.

Operationally, the framework should support review rather than automatic approval. Engineers can inspect the condition evidence and cluster geometry, traffic planners can inspect closure and rerouting assumptions, and asset managers can inspect budget--preference regimes. The modular outputs create points at which domain experts can reject or revise an assumption without discarding the whole analysis.

\subsection{Computational considerations}

Exhaustive enumeration is exact and trivial for seven projects, but it does not scale to a regional programme with hundreds of candidates. With additive project scores and linear constraints, the decision stage is a mixed-integer linear programme and can be solved using standard branch-and-bound methods. The more expensive step may be the repeated service simulation required to generate $D_c$ or $D(x)$.

Baseline caching reduces road-network computation because every project's relevant OD set is filtered from the same stored paths. Project simulations can also be evaluated independently when stand-alone disruptions are used. Portfolio-level interaction breaks this separability: each relevant project combination may require another network simulation. Pairwise screening, cut-set analysis, or iterative generation of only the most consequential interaction terms can limit this growth. Approximation should be judged by whether it preserves the portfolio and switching boundaries, not only by its fit to individual disruption scores.

\subsection{Limitations of the Copenhagen study}

Four limitations affect the interpretation of the road results. First, OSM-class demand weights are proxies rather than observed traffic volumes or OD demand. Second, shortest paths use free-flow travel time and do not capture congestion, signals, queue spillback, or time-of-day effects. Third, removing every intersecting edge represents a hard closure; many maintenance activities instead reduce capacity. Fourth, project disruptions are added independently, although simultaneous workzones can interact through shared detours or network cut sets.

These limitations do not invalidate the comparison, but they define its scope. The reported $D_c$ values screen relative network exposure under stated scenarios. They should not be monetized or interpreted as observed traffic impact. Repeated OD sampling is particularly important for low-exposure projects, and disconnected trips should remain visible rather than being mixed silently with ordinary detours.

Uncertainty in condition scores, cost, duration, demand, and residual capacity is another natural extension. Where data support probabilistic inputs, scenario analysis or a risk-averse objective can be used. A multi-period formulation would additionally decide when to intervene, but it requires a defensible deterioration model. Adding those features without suitable data would increase mathematical complexity without improving the credibility of the current case study.

There are also threats to external and construct validity. The study area follows corridors represented in LiRA-CD and may not contain the diversity of topology found in an entire urban road system. The hard-closure scenarios test network exposure but do not represent a specific contractor's traffic-management plan. Finally, the benefit score is constructed from maintenance probability and project size rather than observed post-treatment performance. The empirical conclusion should therefore remain focused: under the stated screening assumptions, network disruption information changes the condition-derived portfolio and the principal switching pattern is robust to the tested variations.

Reproducibility requires preserving the OSM snapshot, coordinate reference system, speed-imputation rules, random seeds, and the precise mapping between condition segments and workzones. OSM is continuously edited, so a later download can change nodes, edges, and feasible detours even when the code is unchanged. Reporting graph size and retaining intermediate project and OD tables are necessary checks, but an archived network extract would provide a stronger basis for exact replication.

\section{Conclusion}

This paper formulated disruption-aware maintenance planning as a modular data-to-decision problem. Condition observations identify maintenance needs; a project-generation operator converts them into implementable interventions; a domain-specific service model evaluates the counterfactual consequences of each intervention; and a constrained portfolio model uses those consequences in the decision. The separation of modules is the basis for transferability, while their physical content remains application-specific.

In the Copenhagen road specialization, counterfactual rerouting changes the selected portfolio relative to condition-and-cost planning. The high-disruption ranking is stable over repeated OD samples, and the principal disruption-aware choice is robust to the tested modelling assumptions. At the same time, the budget--preference analysis shows that the recommendation is not fixed: it changes in interpretable regimes as the decision maker's tolerance for service disruption changes.

The main empirical conclusion is therefore not that one Copenhagen workzone should always be preferred. It is that temporary service disruption can materially alter which condition-derived projects fit a maintenance programme, and that the change can be located and tested rather than hidden inside an arbitrary penalty. Future work should replace proxy demand with calibrated flows, represent partial-capacity interventions, simulate interacting projects, and validate the module-replacement principle on another infrastructure domain.

\bibliographystyle{IEEEtran}
{\small
\bibliography{references,references-journal-version2}
}

\end{document}